\documentclass{article}

\usepackage{microtype}
\usepackage{graphicx}
\usepackage{booktabs}
\usepackage{multirow}
\usepackage{amsmath,amssymb}
\usepackage{xcolor}
\usepackage{tikz}
\usetikzlibrary{arrows.meta,positioning,fit,calc}
\usepackage{pgfplots}
\pgfplotsset{compat=1.18}
\definecolor{cOurs}{HTML}{2A78D6}
\definecolor{cSRV}{HTML}{EB6834}
\definecolor{cADMM}{HTML}{1BAF7A}
\definecolor{cBase}{HTML}{A3A29C}
\definecolor{cRef}{HTML}{52514E}
\usepackage{hyperref}

\usepackage[accepted]{mlsys2025}
\makeatletter
\renewcommand{\Notice@String}{}
\def\toptitlebar{\vskip .25in}
\def\bottomtitlebar{\vskip .3in}
\AtBeginDocument{\renewcommand{\headrulewidth}{0pt}}
\makeatother

\newcommand{\ours}{ReCast}
\newcommand{\Ltok}{\mathcal{L}_{\mathrm{tok}}}
\newcommand{\PH}{\mathcal{P}_{H}}

\newcommand{\best}[1]{\textbf{#1}}
\newcommand{\grey}[1]{{\color{gray}#1}}

\mlsystitlerunning{ReCast: Error-Compensating Weight Shaping for Ultra-Low-Bit Quantization}

\begin{document}

\twocolumn[
\mlsystitle{ReCast: Error-Compensating Weight Shaping for Ultra-Low-Bit Quantization}

\begin{mlsysauthorlist}
\mlsysauthor{Zi Yang}{alb}
\mlsysauthor{Naigang Wang}{ibm}
\mlsysauthor{Penghang Yin}{alb}
\end{mlsysauthorlist}
\mlsysaffiliation{alb}{University at Albany, SUNY}
\mlsysaffiliation{ibm}{IBM T. J. Watson Research Center}
\mlsyscorrespondingauthor{Zi Yang}{zyang8@albany.edu}

\mlsyskeywords{Quantization, LLM, Post-training quantization, Preprocessing}

\vskip 0.3in

\begin{abstract}
Uniform weight-only quantization below 4 bits remains challenging due to the mismatch between pretrained weights and coarse quantization grids, compounded by quantization errors that accumulate across transformer blocks. We introduce \ours{}, a block-wise preprocessing method that adapts weights to an existing quantizer while compensating for upstream quantization errors. Its core component, \emph{weight shaping}, optimizes each block's floating-point weights to reconstruct full-precision block outputs from inputs produced by the quantized prefix. A token-balanced reconstruction loss mitigates the dominance of high-magnitude tokens, while a grid-attraction penalty promotes alignment with representable weight values. Jointly with weight shaping, \emph{prefix rescaling} optimizes the quantization scales of preceding blocks while keeping their integer codes fixed, providing additional flexibility for cross-block error compensation. The shaped weights are subsequently quantized using an existing quantizer, preserving a standard uniform low-bit representation without additional inference overhead. Experiments on Llama and Qwen3 models ranging from 1.7B to 70B parameters across ternary, 2-bit, and 3-bit quantization demonstrate that \ours{} achieves the best overall performance among the evaluated uniform scalar methods without end-to-end training. The proposed preprocessing substantially improves the quantization accuracy of RTN and GPTQ and yields further gains when combined with stronger learned rounding methods.
\end{abstract}
]

\printAffiliationsAndNotice{}

\section{Introduction}
\label{sec:intro}
Weight-only quantization reduces the memory footprint and weight-transfer cost of serving large language models (LLMs). Quantization to 3 bits and below offers substantial compression and can enable single-GPU deployment of models with tens of billions of parameters~\cite{gsq}. Preserving accuracy at these precisions, however, remains challenging. Standard post-training quantization (PTQ) methods such as GPTQ~\cite{frantar2023gptq} and AWQ~\cite{lin2024awq} perform well at 4 bits but degrade substantially as the number of representable values decreases.

Existing approaches improve ultra-low-bit accuracy through more expressive representations or more extensive training. Vector and trellis codebooks~\cite{egiazarian2024aqlm,tseng2024quipsharp,tseng2024qtip} and non-uniform grids~\cite{kim2024squeezellm} provide greater representational flexibility but require specialized decoding kernels. Rotation-based methods redistribute outliers, with online rotations adding inference operations~\cite{ashkboos2024quarot,liu2025spinquant}. Methods such as EfficientQAT and PV-Tuning recover accuracy through end-to-end training of the quantized model~\cite{malinovskii2024pvtuning,chen2024efficientqat}. These advances motivate a complementary goal of improving low-bit accuracy through block-wise calibration while retaining a standard uniform format and avoiding end-to-end training.

We focus on the limitations of rounding the pretrained weights directly. Rounding-based methods such as RTN, GPTQ, SignRound~\cite{cheng2023signround,signroundv2}, and ADMM-Q~\cite{admmq} mainly optimize integer assignments and scales for weights that were trained without quantization constraints. At ultra-low precision, these weights can be poorly aligned with the available grid, limiting the accuracy that rounding alone can recover. Sequential quantization introduces a further challenge because each block receives inputs perturbed by earlier quantization decisions. Improving grid alignment and compensating for upstream errors therefore need to be considered together.

\begin{figure*}[t]
\centering
\includegraphics[width=0.88\textwidth]{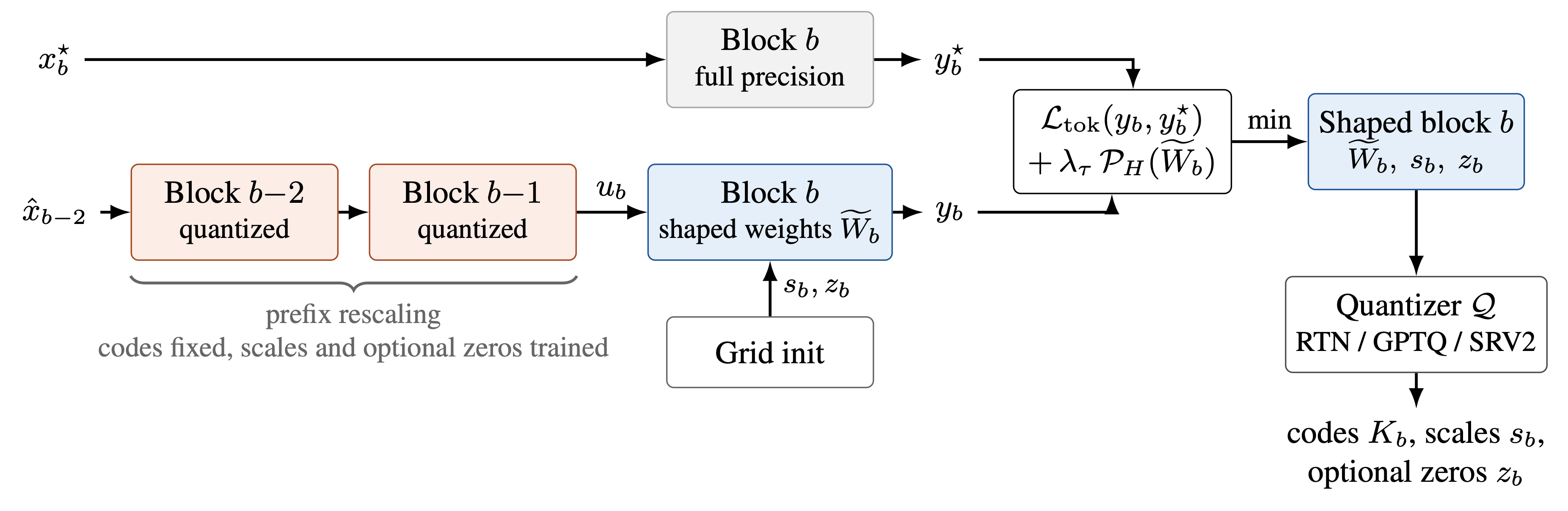}
\vspace{-15pt}
\caption{\ours{} on one transformer block. The current block is shaped in floating point while the prefix is rescaled with its codes fixed, and a quantizer then assigns the final codes.}
\label{fig:pipeline}
\end{figure*}

We introduce \ours{}, a block-wise preprocessing method that adapts floating-point weights before quantization. As shown in Figure~\ref{fig:pipeline}, \emph{Grid Initialization} first chooses an initial grid for each weight group. \emph{Weight Shaping} then adjusts the current block's weights to recover the full-precision model's block output from quantized upstream inputs, while a grid-attraction penalty encourages compatibility with the quantization grid. A token-balanced reconstruction loss prevents a few high-magnitude tokens from dominating optimization~\cite{sun2024massive,xiao2024streamingllm}. Alongside shaping, \emph{Prefix Rescaling} adjusts the scales of preceding quantized blocks with their integer codes frozen. Together, these components allow the current block and its prefix to compensate for accumulated error while preparing the current block's weights for quantization.

Unlike rounding-centric methods, \ours{} jointly optimizes an unquantized current block and an already quantized prefix before assigning the current block's integer codes. The current block's floating-point weights are shaped for reconstruction and grid alignment, while the prefix is adjusted through its quantization scales with its codes fixed. Only after this joint optimization are the shaped weights and optimized grid passed to an existing quantizer. This separates weight preparation from code assignment while allowing previously quantized blocks to participate in error compensation. The resulting model retains a standard uniform low-bit representation and requires no additional inference operations.

We evaluate \ours{} on Llama and Qwen3 models at ternary, 2-bit, and 3-bit precision. Across these settings, preprocessing makes simple quantizers competitive with learned rounding methods and further improves a strong learned quantizer without requiring end-to-end training. The benefits extend beyond zero-shot task averages. On Llama-3.1-8B at 2 bits, \ours{} improves SignRoundV2's 5-shot MMLU accuracy from 50.78 to 54.90 using the same calibration windows, demonstrating gains in knowledge retention even when the improvement in average zero-shot accuracy is modest.

\begin{figure}[t]
\centering
\includegraphics[width=\columnwidth]{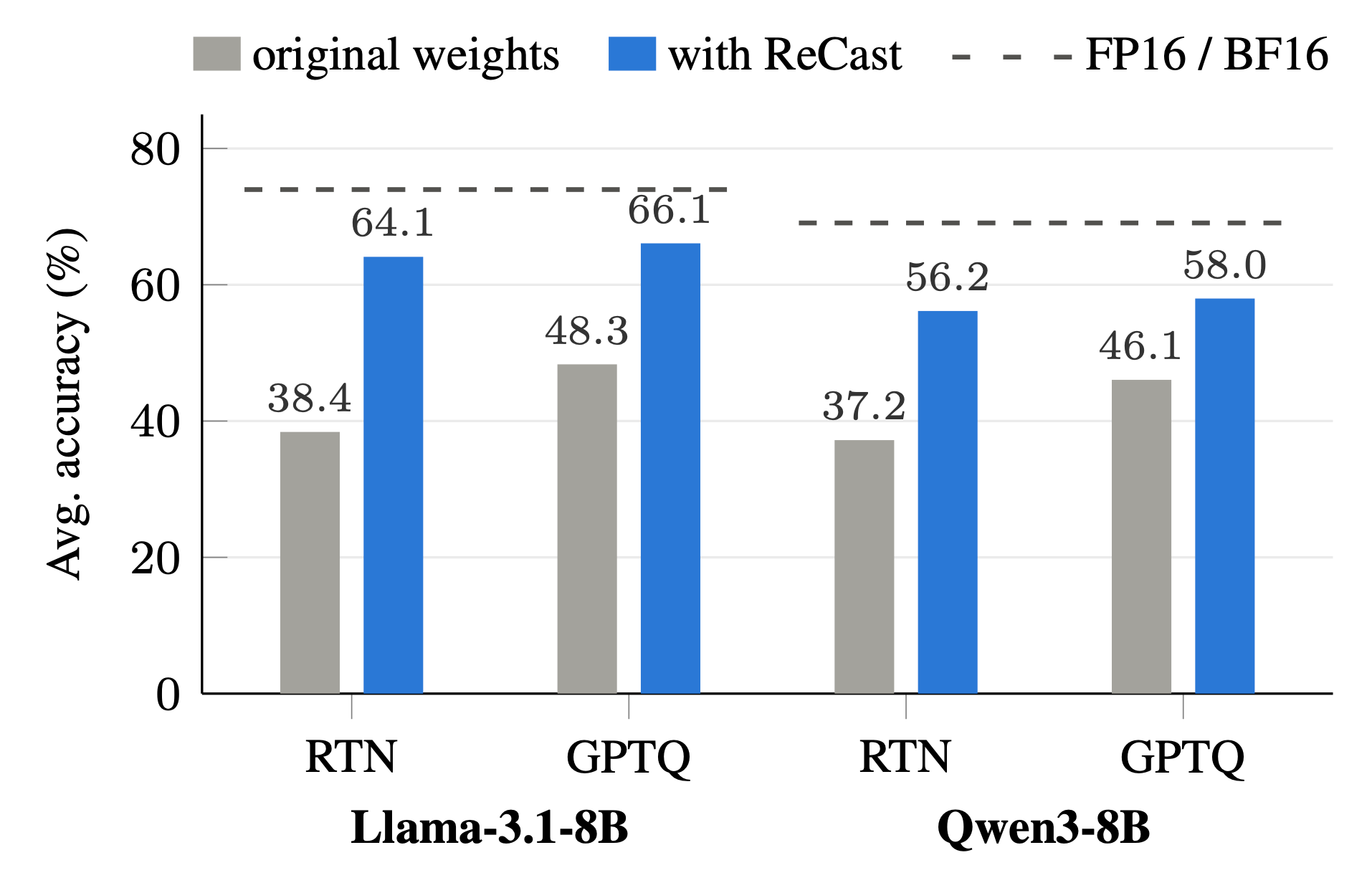}
\vspace{-15pt}
\caption{\textbf{Same quantizer, with and without \ours{}.} 2-bit, average zero-shot accuracy. Dashed lines mark full precision.}
\label{fig:teaser}
\end{figure}

\textbf{Contributions.}
\begin{itemize}
\item We propose \ours{}, a block-wise preprocessing framework that jointly shapes floating-point weights and rescales the quantized prefix to prepare each block for low-bit quantization while compensating for upstream errors.

\item We combine token-balanced reconstruction with grid-aware regularization to prevent high-magnitude tokens from dominating optimization and reduce the rounding error of the shaped weights. Joint prefix rescaling provides additional flexibility to recover the full-precision block output while keeping previously assigned integer codes fixed.

\item We demonstrate across model families, sizes, and low-bit precisions that \ours{} makes simple quantizers competitive with learned rounding methods and further improves a strong learned rounder, with gains in both downstream accuracy and knowledge retention.
\end{itemize}

\section{Related Work}
\label{sec:related}

\paragraph{Rounding-centric PTQ.} Most PTQ methods center on rounding, optimizing the integer assignment and scales of the pretrained weights. AdaRound~\cite{nagel2020adaround} and BRECQ~\cite{li2021brecq} learn rounding decisions against a layer or block reconstruction loss. GPTQ~\cite{frantar2023gptq} rounds columns in sequence and compensates the error on the remaining columns with the inverse Hessian, and QuIP~\cite{chee2023quip} shows that this update is equivalent to its LDLQ adaptive rounding. SignRound~\cite{cheng2023signround} learns bounded rounding offsets and scale multipliers with signed gradient descent, and SignRoundV2~\cite{signroundv2} adds loss filtering and a pre-tuning scale search. ADMM-Q~\cite{admmq} solves the layer-wise problem with ADMM and pairwise code swaps, and COMQ~\cite{zhang2025comq} minimizes the layer-wise reconstruction error by backpropagation-free coordinate descent. Several methods target the error that accumulates across layers and blocks. GPFQ~\cite{zhang2023gpfq} rounds each neuron's weights sequentially so that its output on the already quantized upstream activations tracks the full-precision output, with provable error bounds. GPTAQ~\cite{li2025gptaq} calibrates each layer against the full-precision output instead of its own quantized input, Qronos~\cite{zhang2026qronos} extends GPTQ-style updates to correct the error inherited from previously quantized layers at each rounding step, CBQ~\cite{ding2025cbq} reconstructs several blocks jointly with low-rank rounding, and TesseraQ~\cite{li2024tesseraq} combines block reconstruction with progressive rounding and dequantization-scale tuning. The rounding backends we evaluate mainly optimize code assignment and scales, and GPTQ adjusts the remaining weights of a layer only to compensate for its own rounding error. \ours{} instead optimizes the floating-point weights explicitly through block reconstruction before such a backend runs, and it compensates upstream error by rescaling already quantized blocks with their codes fixed rather than by revisiting their rounding.

\paragraph{Weight preprocessing.} A second line transforms the weights before rounding. SmoothQuant~\cite{xiao2023smoothquant} and AWQ~\cite{lin2024awq} rescale channels to move difficulty between activations and weights. QuIP~\cite{chee2023quip} and QuIP\#~\cite{tseng2024quipsharp} apply random orthogonal and Hadamard transforms to make the weights incoherent, and QuaRot and SpinQuant~\cite{ashkboos2024quarot,liu2025spinquant} rotate the hidden space to spread outliers. These rotations often require online transforms at inference. MagR~\cite{zhang2024magr} solves an $\ell_\infty$-regularized least-squares problem per linear layer that shrinks the largest weights while preserving the layer output, and then applies RTN or GPTQ. These transforms optimize a proxy (channel balance, incoherence, or maximum magnitude) rather than the rounding error itself, and they act on one layer at a time. Another line regularizes weights during training to make them easier to quantize. SinReQ~\cite{elthakeb2019sinreq} adds a periodic penalty that pulls weights toward quantization levels, bin regularization~\cite{han2021binreg} concentrates the weights of each quantization bin around its center, and KURE~\cite{shkolnik2020kure} shapes the weight distribution through its kurtosis. These regularizers act on the training of the full network. \ours{} applies an input-energy-weighted periodic penalty within post-training block reconstruction, optimizes the block output together with it, and corrects the drift that accumulates across blocks.

\paragraph{Expressive formats.} QuIP\#~\cite{tseng2024quipsharp} and AQLM~\cite{egiazarian2024aqlm} quantize weights to vector codebooks, QTIP~\cite{tseng2024qtip} uses trellis-coded quantization, and SqueezeLLM~\cite{kim2024squeezellm} uses per-channel non-uniform grids. These formats represent weights more accurately than a uniform grid at the same width, but each needs a dedicated decode kernel. \ours{} keeps the uniform format and closes much of the gap through preprocessing, and Section~\ref{sec:results} compares it with QTIP, PV-Tuning and SqueezeLLM.

\paragraph{Training-based low-bit methods.} OmniQuant~\cite{shao2024omniquant} learns clipping and equivalent transforms block by block. EfficientQAT~\cite{chen2024efficientqat} adds block-wise quantization-aware training and end-to-end scale training on 16.8M tokens. PV-Tuning~\cite{malinovskii2024pvtuning} fine-tunes codebook models end to end. Quantization-aware training can also be combined with tensor compression~\cite{yang2023qatt}, and rank-adaptive tensor-compressed training reduces both model size and training cost~\cite{yang2024comera}. CLoQ~\cite{deng2025cloq} calibrates the LoRA initialization for fine-tuning quantized LLMs. GSQ~\cite{gsq} learns scalar grids with a Gumbel-softmax~\cite{jang2017gumbel} relaxation of the code assignment and then fine-tunes the scales end to end. These methods train against quantized forward passes. \ours{} shapes the current block in floating point, trains only the scales of a short quantized prefix, and leaves end-to-end fine-tuning optional, and we report results with and without it.

\section{Method}
\label{sec:method}

\subsection{Overview}
\label{sec:format}

Quantization proceeds one transformer block at a time. When block $b$ is quantized, its input already carries the errors of the upstream quantized blocks, and its pretrained weights are poorly aligned with the few available grid levels. A quantizer that only chooses codes for these fixed weights must absorb both errors at once. As shown in Figure~\ref{fig:pipeline} and Algorithm~\ref{alg:qs}, \ours{} instead optimizes the block before it is quantized. It jointly adjusts the floating-point weights of the current block and the scales of the preceding quantized blocks, so that the block reproduces the full-precision output while its weights move toward the grid. An existing quantizer then assigns the integer codes, and the chain moves to the next block.

Each quantized linear layer stores integer codes $K\in\{0,\dots,M\}$, with $M=2^B-1$ for $B$-bit and $M=2$ for ternary quantization, per-group scales $s$ and, optionally, zero-points $z$, and is evaluated as
\begin{equation}
\widehat W=s\odot(K-z),
\end{equation}
where a group is $g$ consecutive input weights of one output row, or the whole row in the per-channel setting. We write $F_b(\cdot\,;W)$ for block $b$ with weights $W$ and $F_b^{\mathrm q}$ for the same block evaluated with its integer codes and current scales and zero-points.

\subsection{Joint Weight Shaping and Prefix Rescaling}
\label{sec:prefix}
\label{sec:shaping}

\paragraph{Reconstruction with prefix rescaling.}
For block $b$, let $W_b^{(0)}$ denote its pretrained weights and $x_b^\star$ its input from the full-precision preceding blocks. The reconstruction target and the current block's output are
\begin{equation}
y_b^\star = F_b(x_b^\star; W_b^{(0)}),
\qquad
y_b = F_b(u_b; \widetilde W_b),
\end{equation}
where $\widetilde W_b$ are the trainable floating-point weights and $u_b$ is the input produced by the quantized preceding blocks. Matching $y_b$ to $y_b^\star$ allows the current block to compensate for upstream quantization errors. To provide additional flexibility, we jointly adjust the quantization parameters of a local prefix consisting of blocks $a,\dots,b-1$ with $a=\max(1,b-w)$, where $w$ specifies the maximum number of preceding blocks included in the optimization. Within this prefix,
\begin{equation}
\widehat W_j=s_j\odot(K_j-z_j),
\qquad a\le j<b,
\end{equation}
the integer codes $K_j$ remain fixed, while the scales $s_j$ and optional zero-points $z_j$ are trainable. At each optimization step, $u_b$ is recomputed by passing the cached quantized input $\hat x_a$ through the local prefix. Blocks before this prefix remain fixed. Because the window moves with $b$, the scales of each block are refined again while it serves as the prefix of the next $w$ blocks, and they are fixed afterwards.

\paragraph{Token-balanced reconstruction.}
We reconstruct the full-precision block output using a loss that balances relative errors across tokens. A reconstruction loss based on summed squared errors can be dominated by a few high-magnitude tokens~\cite{sun2024massive,xiao2024streamingllm}, leaving ordinary tokens poorly reconstructed (Section~\ref{sec:ablation}). We instead normalize each token's error by its target norm before averaging,
\begin{equation}
\Ltok(y_b,y_b^\star)
=
\frac{1}{T}\sum_{t=1}^{T}
\frac{\lVert y_{b,t}-y_{b,t}^\star\rVert^2}
{\max(\lVert y_{b,t}^\star\rVert^2,\epsilon)},
\end{equation}
where $T$ is the number of tokens in the evaluated batch and $\epsilon=10^{-8}$. 

\begin{figure}[t]
\centering
\includegraphics[width=\columnwidth]{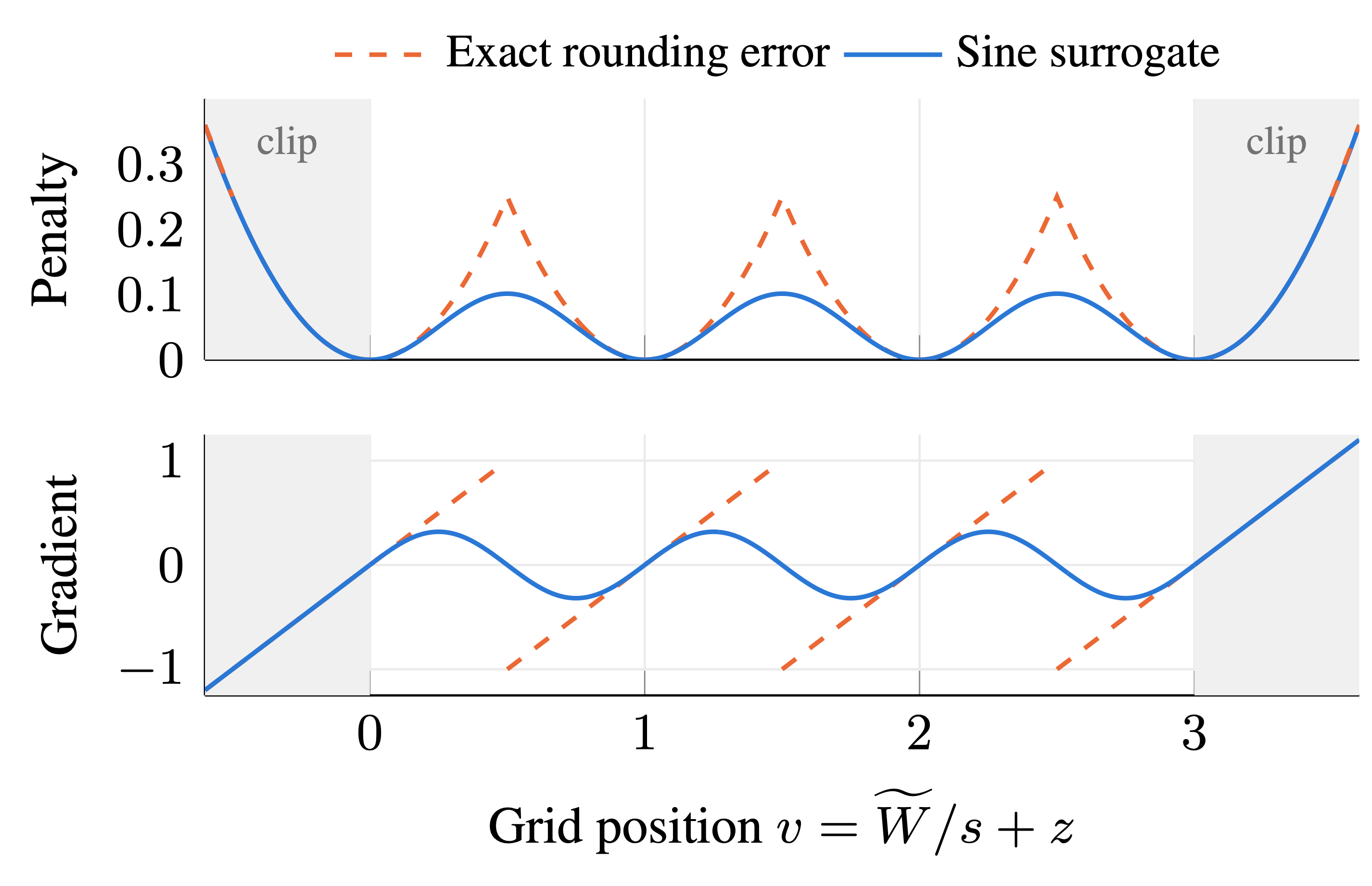}
\vspace{-20pt}
\caption{\textbf{Sine surrogate versus exact rounding error} on a 2-bit grid with $s{=}1$. Top, penalty. Bottom, gradient with respect to $v$. Shaded regions lie outside the grid range.}
\label{fig:penalty}
\end{figure}

\paragraph{Grid attraction.}
Accurate reconstruction with floating-point weights does not ensure that it is preserved after quantization. We therefore regularize the shaped weights toward their quantization grid $\theta_b=(s_b,z_b)$. For each linear layer, define
\begin{equation}
v=\widetilde W/s+z,
\qquad
\bar v=\mathrm{clamp}(v,0,M),
\end{equation}
with group parameters broadcast over their weights. We use the surrogate
\begin{equation}
e=\frac{s}{\pi}\sin(\pi\bar v)+s(v-\bar v).
\end{equation}
Within the grid range, the sine term vanishes at representable values and has maximum magnitude halfway between adjacent levels. Outside the range, the second term penalizes clipping. Compared with the squared exact rounding error $s^2(v-\mathrm{round}(v))^2$, whose gradient grows linearly with the distance to the nearest level and changes sign abruptly at half-integers, the squared surrogate $e^2$ is smooth everywhere. Figure~\ref{fig:penalty} compares the two. Its gradient vanishes both at representable values and halfway between levels, so weights near a level are pulled toward it while weights near the midpoint are not pushed abruptly to either side. The layer penalty is
\begin{equation}
\mathcal P_\ell
=
\frac{\sum_{i,j}h_j e_{ij}^2}
{\sum_{i,j}h_j\widetilde W_{ij}^2},
\qquad
h_j=\mathbb E[x_j^2],
\end{equation}
where $x$ is the layer input. We compute $h_j$ once per block before shaping, from all calibration inputs that the layer receives in the quantized chain, and keep it fixed during optimization. Input-energy weighting emphasizes errors in channels that contribute more strongly to the layer output. For a weight error $\Delta=\widetilde W-\widehat W$, the expected output error of the layer is
\begin{equation}
\mathbb E\lVert\Delta x\rVert^2=\sum_i \Delta_{i,:}\,\mathbb E[xx^\top]\,\Delta_{i,:}^\top\approx\sum_{i,j}h_j\Delta_{ij}^2,
\end{equation}
where the approximation keeps only the diagonal of the input covariance. With $e$ in place of $\Delta$, $\mathcal P_\ell$ is therefore a normalized, diagonal surrogate for the output error that rounding would cause. We average these penalties over the set $\mathcal S_b$ of quantized linear layers in block $b$,
\begin{equation}
\PH(\widetilde W_b,\theta_b)
=
\frac{1}{|\mathcal S_b|}
\sum_{\ell\in\mathcal S_b}\mathcal P_\ell.
\end{equation}

\paragraph{Joint optimization.}
Let $\theta_{\mathrm{prefix}}=\{\theta_j\}_{j=a}^{b-1}$ with $\theta_j=(s_j,z_j)$ denote the trainable parameters of the local prefix. We optimize
\begin{equation}
\min_{\widetilde W_b,\,\theta_b,\,\theta_{\mathrm{prefix}}}
\Ltok(y_b,y_b^\star)
+\lambda_\tau\PH(\widetilde W_b,\theta_b).
\label{eq:obj}
\end{equation}
The reconstruction loss updates $\widetilde W_b$ and
$\theta_{\mathrm{prefix}}$, while the grid-attraction penalty
updates $\widetilde W_b$ and $\theta_b$. Zero-points are
trainable only in the asymmetric variant. We initialize
$\widetilde W_b$ from the pretrained weights and increase
$\lambda_\tau$ linearly from 0 to 1 over the $S$ steps,
where $\tau$ indexes the step,
gradually strengthening grid attraction while maintaining
output reconstruction. After optimization, we retain the
updated prefix parameters and recompute the current block's
input before quantization.

\paragraph{Error decomposition.}
Let $\widehat W_b$ denote the weights of block $b$ after quantization. The error of the deployed block with respect to the full-precision target splits into two parts,
\begin{equation}
\begin{aligned}
F_b(u_b;\widehat W_b)-y_b^\star
={}&\underbrace{F_b(u_b;\widetilde W_b)-y_b^\star}_{\text{pre-rounding reconstruction error}}\\
&+\underbrace{F_b(u_b;\widehat W_b)-F_b(u_b;\widetilde W_b)}_{\text{change introduced by rounding}}.
\end{aligned}
\end{equation}
The token-balanced loss controls the first term across all tokens rather than a few high-norm ones. Grid attraction targets the second term through a weight-space proxy, so lowering $\PH$ does not guarantee a smaller block error. Prefix rescaling changes $u_b$, which gives the chain additional freedom to reduce the first term without forcing $\widetilde W_b$ away from its grid.

\subsection{Initialization and Quantization}
\label{sec:rounding}

\paragraph{Grid initialization.}
Before joint optimization, we select each group's grid
by minimizing the input-weighted RTN error,
\begin{equation}
(s_g,z_g)
=
\arg\min_{(s,z)\in\mathcal C_g}
\sum_j h_j
\big(W_{g,j}-Q_{s,z}(W_{g,j})\big)^2.
\label{eq:gridinit}
\end{equation}
Each group selects its own candidate independently.
The candidate set $\mathcal C_g$ varies both the
zero-point $z$ and the clipping ratio
$c\in\{0.35,0.40,\dots,0.95,1.0\}$.
For each candidate, we set
\begin{equation}
s=c\cdot\max\left(
\frac{[-\min_j W_{g,j}]_+}{z},
\frac{[\max_j W_{g,j}]_+}{M-z}
\right),
\end{equation}
where $[r]_+=\max(r,0)$ and $Q_{s,z}(\omega)=s\,(\mathrm{clamp}(\mathrm{round}(\omega/s+z),0,M)-z)$
is round-to-nearest on the grid $(s,z)$.
Terms with zero denominators are omitted.
For interior zero-points, $c=1$ gives a grid covering
the group's weight range, while smaller values allow
clipping.

For the signed uniform format, we search
$z\in\{z_0,z_0-1\}$ with $z_0=2^{B-1}$,
allowing each group to choose between two grid orientations.
At 2 bits, these correspond to
$s\cdot\{-2,-1,0,1\}$ and $s\cdot\{-1,0,1,2\}$.
The selected zero-point remains fixed during optimization.
For ternary quantization, $z=1$ already gives the
symmetric grid $s\cdot\{-1,0,1\}$, so no orientation
is searched.
For the asymmetric format, we search
$z\in\{0,\tfrac12,1,\dots,M\}$ and subsequently
optimize the selected zero-point jointly with the scale.

\paragraph{Plug-in quantization.}
After joint optimization, an existing quantizer maps
the shaped weights and optimized grid to integer codes,
using the input recomputed through the rescaled prefix,
\begin{equation}
(K_b,s_b,z_b)
\leftarrow
\mathcal Q(\widetilde W_b,s_b,z_b;u_b).
\end{equation}
RTN and GPTQ retain the grid produced by preprocessing,
while learned rounding methods such as SignRoundV2
may further adjust its scales.
The resulting quantized block is then used to produce
inputs for subsequent blocks.

\paragraph{Format compatibility.}
\ours{} preserves the underlying uniform quantization
format, storing integer codes and per-group scales,
with optional zero-points for asymmetric quantization.
In the signed format, a group with the mirrored
orientation stores reversed codes and a negated scale,
so every group decodes with the same fixed zero-point
and the sign of the scale encodes the orientation.
The shaped weights and rescaled prefix require no
additional parameters or operations at inference.
The resulting models can therefore use existing
kernels for the corresponding formats.

\begin{algorithm}[t]
\caption{\ours{} with a plug-in quantizer $\mathcal Q$}
\label{alg:qs}
\begin{algorithmic}
\STATE {\bfseries Input:} Pretrained model, calibration data $X$,
quantizer $\mathcal Q$, prefix width $w$, steps $S$
\STATE $x_1^\star\leftarrow X$, \quad $\hat x_1\leftarrow X$
  \quad (clean and quantized inputs)
\FOR{$b=1$ {\bfseries to} $L$}
  \STATE $\widetilde W_b\leftarrow W_b^{(0)}$,
    \quad $\theta_b=(s_b,z_b)\leftarrow
    \mathrm{InitGrid}(W_b^{(0)},\hat x_b)$
  \STATE $y_b^\star\leftarrow F_b(x_b^\star;W_b^{(0)})$
    \quad (clean target)
  \STATE $a\leftarrow\max(1,b-w)$
    \quad (prefix starts at block $a$)
  \FOR{$\tau=1$ {\bfseries to} $S$}
    \STATE $u_b\leftarrow F_{b-1}^{\mathrm q}\circ\cdots\circ F_a^{\mathrm q}(\hat x_a)$
      \quad (quantized prefix)
    \STATE $y_b\leftarrow F_b(u_b;\widetilde W_b)$
      \quad (floating-point current block)
    \STATE Joint Adam step using Eq.~(\ref{eq:obj}) on
      $\widetilde W_b,\theta_b,\{\theta_j\}_{j=a}^{b-1}$
  \ENDFOR
  \STATE Refresh $\hat x_{a+1},\ldots,\hat x_b$,
    \quad $u_b\leftarrow\hat x_b$
  \STATE $(K_b,s_b,z_b)\leftarrow
    \mathcal Q(\widetilde W_b,s_b,z_b;u_b)$
    \quad (quantize block $b$)
  \STATE $x_{b+1}^\star\leftarrow y_b^\star$,
    \quad $\hat x_{b+1}\leftarrow F_b^{\mathrm q}(\hat x_b)$
\ENDFOR
\STATE {\bfseries Output:} Integer codes, scales, and optional zero-points
\end{algorithmic}
\end{algorithm}

\section{Experiments}
\label{sec:results}
\label{sec:setup}

We evaluate \ours{} on Llama-3.1~\cite{grattafiori2024llama3} and Qwen3~\cite{yang2025qwen3} models under the protocols of GSQ and ADMM-Q, respectively.

\paragraph{Common settings.} Every block is optimized for 1000 steps with prefix width $w{=}2$, using Adam~\cite{kingma2015adam} with learning rate $2{\times}10^{-5}$, micro-batches of two 2048-token calibration windows and seed 0. A separate set of held-out windows from the same corpus, 64 for Llama and 16 for Qwen3, is used only for the diagnostics in Section~\ref{sec:ablation}. We run SignRoundV2 with its official implementation and default settings on exactly the same calibration windows as \ours{}, and \ours{}+SRV2 uses the same rounding step with the same settings. Results marked $^\dagger$ are quoted from the corresponding papers, and all other results are measured in our stack. We report WikiText-2~\cite{merity2017pointer} perplexity at context length 2048 and zero-shot accuracy with lm-eval~\cite{gao2024lmeval}. Reported bits per weight (bpw) include codes, scales and zero-points. Fine-tuning refers only to the optional end-to-end scale refinement described in Section~\ref{sec:main}. The block-wise optimization of \ours{} is part of preprocessing, and unless stated otherwise, results use no end-to-end refinement. Appendix~A of the supplementary material lists the complete settings.

\subsection{Main Results}
\label{sec:main}

\subsubsection{Llama-3.1}

We evaluate Llama-3.1-8B/70B-Instruct under GSQ's
setting, using group size $g=128$ and 512 FineWeb-Edu~\cite{penedo2024fineweb}
calibration windows of 2048 tokens.
GSQ itself trains each block for 20 epochs on 16
times more data and runs 10 and 68 hours for 8B and
70B on 8 H200 GPUs. It also keeps the block-1
down projection of Llama-3.1-8B in full precision,
while \ours{} quantizes every linear layer within the transformer blocks.
We report average \texttt{acc\_norm} over five
zero-shot tasks, including ARC-Challenge, ARC-Easy~\cite{clark2018arc},
HellaSwag~\cite{zellers2019hellaswag}, PIQA~\cite{bisk2020piqa}, and WinoGrande~\cite{sakaguchi2021winogrande}.
We apply the same setting to the Llama-3-8B base
model in Section~\ref{sec:plugin}.

\begin{table*}[t]
\begin{minipage}[t]{0.485\textwidth}
\vspace{0pt}
\centering
\caption{\textbf{Llama-3.1-Instruct without end-to-end refinement.} Five-task accuracy$\uparrow$, $g{=}128$. $^\dagger$From GSQ.}
\label{tab:llama31}
\small
\setlength{\tabcolsep}{3pt}
\begin{tabular*}{\linewidth}{
@{\extracolsep{\fill}} l c rr @{}}
\toprule
Method & bpw & 8B & 70B \\
\midrule
FP16 & 16 & 73.97 & 78.99 \\
\midrule
\multicolumn{4}{l}{\emph{2-bit}} \\
GPTQ$^\dagger$
& 2.25 & 37.53 & 57.38 \\
QuIP$^\dagger$
& 2.25 & 39.20 & 61.57 \\
GSQ$^\dagger$ (block-wise)
& 2.13 & 65.54 & 74.45 \\
SignRoundV2
& 2.125 & 65.30 & 75.45 \\
\ours{}+GPTQ
& 2.125 & 66.08 & 75.60 \\
\ours{}+SRV2
& 2.125 & 66.21 & 75.53 \\
\ours{}+GPTQ, asym
& 2.25 & 67.07 & \best{76.98} \\
\ours{}+SRV2, asym
& 2.25 & \best{68.57} & 76.71 \\
\midrule
\multicolumn{4}{l}{\emph{Ternary}} \\
SignRoundV2
& 1.71 & 60.31 & 70.95 \\
\ours{}+GPTQ
& 1.71 & 59.93 & 72.66 \\
\ours{}+SRV2
& 1.71 & \best{62.09} & \best{73.21} \\
\midrule
\multicolumn{4}{l}{\emph{3-bit}} \\
GPTQ$^\dagger$
& 3.25 & 59.18 & 77.01 \\
QuIP$^\dagger$
& 3.25 & 71.02 & 77.51 \\
GSQ$^\dagger$
& 3.13 & 72.32 & 77.99 \\
\ours{}+GPTQ
& 3.125 & \best{72.74} & \best{78.63} \\
\ours{}+SRV2
& 3.125 & 72.70 & -- \\
\bottomrule
\end{tabular*}
\end{minipage}
\hfill
\begin{minipage}[t]{0.485\textwidth}
\vspace{0pt}
\centering
\caption{\textbf{Llama-3.1-Instruct after scale refinement.} Same setting as Table~\ref{tab:llama31}. Gray rows are codebook or trellis formats. $^\dagger$From GSQ.}
\label{tab:llamaft}
\small
\setlength{\tabcolsep}{3pt}
\begin{tabular*}{\linewidth}{
@{\extracolsep{\fill}} l c rr @{}}
\toprule
Method & bpw & 8B & 70B \\
\midrule
\multicolumn{4}{l}{\emph{2-bit}} \\
EfficientQAT$^\dagger$
& 2.25 & 63.79 & 71.43 \\
GSQ$^\dagger$
& 2.13 & 68.55 & 75.57 \\
SignRoundV2
& 2.125 & 67.80 & 76.72 \\
\ours{}+GPTQ
& 2.125 & 67.93 & 77.14 \\
\ours{}+SRV2
& 2.125 & 67.58 & 76.82 \\
\ours{}+GPTQ, asym
& 2.25 & 68.77 & \best{77.63} \\
\ours{}+SRV2, asym
& 2.25 & \best{69.69} & 77.19 \\
\midrule
\multicolumn{4}{l}{\emph{Ternary}} \\
GSQ$^\dagger$
& 1.71 & 63.44 & -- \\
SignRoundV2
& 1.71 & 63.83 & 74.52 \\
\ours{}+GPTQ
& 1.71 & 63.12 & \best{75.52} \\
\ours{}+SRV2
& 1.71 & \best{64.56} & 75.32 \\
\midrule
\multicolumn{4}{l}{\emph{3-bit}} \\
EfficientQAT$^\dagger$
& 3.25 & 72.02 & 77.40 \\
\ours{}+GPTQ
& 3.125 & \best{73.00} & \best{79.17} \\
\midrule
\multicolumn{4}{l}{\emph{Other formats}} \\
\grey{PV-Tuning$^\dagger$, 2-bit}
& \grey{2.27 / 2.07}
& \grey{69.83} & \grey{76.27} \\
\grey{QTIP$^\dagger$, 2-bit}
& \grey{2.00}
& \grey{69.88} & \grey{77.25} \\
\grey{QTIP$^\dagger$, 3-bit}
& \grey{3.00}
& \grey{72.81} & \grey{78.17} \\
\bottomrule
\end{tabular*}
\end{minipage}
\end{table*}

\paragraph{Without end-to-end refinement.}
As Table~\ref{tab:llama31} shows, across 2-bit,
ternary and 3-bit precision, \ours{} achieves the
highest accuracy among the compared uniform
formats at both model sizes.
At 2 bits it improves on GSQ's block-wise stage
and on SignRoundV2 run with the same calibration
windows, and the advantage widens under ternary
quantization, where the coarser grid leaves less
room for rounding alone to recover the error.
At 3 bits the gaps shrink, but \ours{}+GPTQ
remains above GSQ and comes within half a point
of FP16 on 70B.

The improvements also extend to other scalar
quantization settings.
As Figure~\ref{fig:srv2gain} shows, with per-channel
scales, which make rounding harder, \ours{}+SRV2
improves on SignRoundV2 by 3.4 points on Llama-3.1-8B.
With a stored zero-point, \ours{} without end-to-end
refinement exceeds EfficientQAT, which trains
the quantized model end to end, at both sizes.

\paragraph{With scale refinement.}
We optionally refine quantization scales by
KL distillation~\cite{hinton2015distilling} from the full-precision model,
keeping integer codes fixed.
We use GSQ's 16.8M-token FineWeb-Edu budget
for \ours{} and SignRoundV2.
Table~\ref{tab:llamaft} compares these results
with GSQ's scale-only refinement and methods
using other training procedures or formats.

Refinement improves all methods and narrows the
differences between them.
With a stored zero-point, refined \ours{} comes
close to the codebook and trellis methods
PV-Tuning and QTIP while keeping a uniform format.
The refined ternary 70B model matches GSQ's
refined 2-bit model with fewer bits per weight,
and the refined 3-bit 70B model matches FP16.

\subsubsection{Qwen3}

We follow ADMM-Q's setting for
Qwen3-1.7B/4B/8B/14B-Base and Qwen3-32B,
using per-channel quantization and
128 WikiText-2 training windows of 2048 tokens.
We report the nine-task zero-shot average of ADMM-Q, which uses acc\_norm for PIQA, ARC-Easy, ARC-Challenge, HellaSwag and OpenBookQA~\cite{mihaylov2018openbookqa} and accuracy for WinoGrande, BoolQ~\cite{clark2019boolq}, RTE~\cite{wang2019glue} and SIQA~\cite{sap2019socialiqa}, together with perplexity on WikiText-2 and C4~\cite{raffel2020t5}.

\begin{table*}[t]
\centering
\caption{\textbf{Qwen3 at 2 bits per channel.} Nine-task accuracy$\uparrow$ and perplexity$\downarrow$. Gray rows are non-uniform grids. $^\dagger$From ADMM-Q.}
\label{tab:qwen}
\small
\setlength{\tabcolsep}{3pt}
\resizebox{\textwidth}{!}{%
\begin{tabular}{l *{15}{r}}
\toprule
& \multicolumn{3}{c}{1.7B}
& \multicolumn{3}{c}{4B}
& \multicolumn{3}{c}{8B}
& \multicolumn{3}{c}{14B}
& \multicolumn{3}{c}{32B} \\
\cmidrule(lr){2-4}
\cmidrule(lr){5-7}
\cmidrule(lr){8-10}
\cmidrule(lr){11-13}
\cmidrule(lr){14-16}
Method
& Acc & Wiki & C4
& Acc & Wiki & C4
& Acc & Wiki & C4
& Acc & Wiki & C4
& Acc & Wiki & C4 \\
\midrule
BF16
& 62.54 & 9.40 & 15.42
& 66.72 & 7.90 & 13.31
& 69.07 & 7.00 & 11.91
& 71.75 & 6.38 & 10.99
& 71.49 & 7.61 & 12.45 \\
\midrule
GPTQ$^\dagger$
& 36.74 & 441.7 & 1301
& 42.54 & 27.75 & 72.68
& 41.40 & 32.88 & 89.37
& 41.67 & 40.98 & 125.9
& 52.77 & 35.95 & 553.2 \\
AWQ$^\dagger$
& 37.37 & 2.5e7 & 2.7e7
& 36.61 & 1.9e7 & 2.1e7
& 37.86 & 3.4e7 & 2.8e7
& 37.50 & 2.1e7 & 1.9e7
& 36.57 & 5.1e6 & 4.4e6 \\
LDLQ$^\dagger$
& 36.52 & 442.0 & 1280
& 42.64 & 29.78 & 72.96
& 41.21 & 35.00 & 89.64
& 41.61 & 42.31 & 151.3
& 51.20 & 23.21 & 4690 \\
ADMM-Q$^\dagger$
& 37.62 & 42.72 & 252.5
& 43.01 & 24.04 & 66.07
& 47.06 & 17.69 & 45.31
& 51.58 & 12.62 & 36.45
& 55.65 & 18.15 & 50.00 \\
SignRoundV2
& 48.26 & 15.65 & 52.24
& 52.31 & 14.05 & 37.20
& 56.63 & 11.16 & 33.11
& 60.36 & 9.30 & 25.72
& 67.01 & 10.33 & 26.75 \\
\midrule
\ours{}+GPTQ
& 47.32 & 16.96 & 46.07
& 53.86 & 12.03 & 30.41
& \best{57.98} & 10.49 & \best{26.32}
& 61.55 & 9.12 & \best{21.88}
& 66.15 & 10.63 & \best{23.08} \\
\ours{}+SRV2
& \best{49.69} & \best{14.17} & \best{43.50}
& \best{55.56} & \best{11.15} & \best{30.23}
& 56.78 & \best{9.76} & 26.99
& \best{62.83} & \best{8.77} & 24.91
& \best{67.83} & \best{10.00} & 24.83 \\
\midrule
\grey{SqueezeLLM$^\dagger$}
& \grey{42.02} & \grey{154.1} & \grey{240.1}
& \grey{51.33} & \grey{22.81} & \grey{35.60}
& \grey{57.07} & \grey{15.07} & \grey{24.94}
& \grey{60.91} & \grey{10.73} & \grey{17.78}
& \grey{66.51} & \grey{12.82} & \grey{19.94} \\
\grey{ADMM-Q+SqueezeLLM$^\dagger$}
& \grey{46.49} & \grey{17.28} & \grey{47.34}
& \grey{55.02} & \grey{11.80} & \grey{26.06}
& \grey{58.55} & \grey{9.66} & \grey{19.16}
& \grey{62.83} & \grey{8.37} & \grey{16.21}
& \grey{68.25} & \grey{10.07} & \grey{17.64} \\
\bottomrule
\end{tabular}}
\end{table*}

\paragraph{2-bit quantization.}
Per-channel 2-bit quantization is the harder
setting, and every rounder in ADMM-Q's comparison
loses a large part of the full-precision accuracy.
As shown in Table~\ref{tab:qwen}, \ours{}+GPTQ
improves over ADMM-Q by about 10 points at every
model size, and \ours{}+SRV2 improves over SignRoundV2 at every
size with the same calibration windows.
Across the two rounding backends, \ours{} achieves
the highest accuracy and lowest perplexity among
uniform formats at every size, and the remaining
gap to BF16 shrinks as the model grows.

Against the non-uniform ADMM-Q+SqueezeLLM format,
\ours{} reaches comparable accuracy on a uniform
grid, although the non-uniform format keeps lower
C4 perplexity on the larger models.
Preprocessing therefore closes most, but not all,
of the difference between uniform and non-uniform
grids.

\begin{table}[t]
\centering
\caption{\textbf{Qwen3-14B at 3 bits per channel.} Nine-task accuracy and WikiText-2 perplexity. $^\dagger$From ADMM-Q.}
\label{tab:qwen3bit}
\small
\setlength{\tabcolsep}{10pt}
\begin{tabular}{@{} l rr @{}}
\toprule
Method & Acc$\uparrow$ & PPL$\downarrow$ \\
\midrule
BF16 & 71.75 & 6.38 \\
\midrule
GPTQ$^\dagger$ & 64.73 & 9.50 \\
AWQ$^\dagger$ & 53.45 & 14.34 \\
LDLQ$^\dagger$ & 63.94 & 9.47 \\
ADMM-Q$^\dagger$ & 66.53 & 8.16 \\
\ours{}+GPTQ & \best{69.80} & \best{6.90} \\
\bottomrule
\end{tabular}
\end{table}

\paragraph{3-bit quantization.}
Table~\ref{tab:qwen3bit} shows that at 3 bits on
Qwen3-14B-Base, \ours{}+GPTQ again achieves the best
accuracy and perplexity among the quantized methods,
with a clear margin over ADMM-Q and a small
remaining gap to BF16.

\subsubsection{Knowledge Retention}

\begin{table}[t]
\centering
\caption{\textbf{MMLU (5-shot)}$\uparrow$ without end-to-end refinement.}
\label{tab:hard}
\small
\setlength{\tabcolsep}{3pt}
\resizebox{\columnwidth}{!}{%
\begin{tabular}{@{} l rrr @{}}
\toprule
Model & Full prec. & SignRoundV2 & \ours{}+SRV2 \\
\midrule
Llama-3.1-8B, 2-bit
& 68.18 & 50.78 & \best{54.90} \\
Llama-3.1-8B, ternary
& 68.18 & 41.47 & \best{44.12} \\
Llama-3-8B, 2-bit
& 65.40 & 44.35 & \best{49.59} \\
Qwen3-8B, 2-bit
& 76.83 & 42.40 & \best{44.54} \\
Qwen3-14B, 2-bit
& 80.50 & 54.06 & \best{57.11} \\
\bottomrule
\end{tabular}}
\end{table}

We evaluate 5-shot MMLU~\cite{hendrycks2021mmlu} accuracy without a chat
template to complement the zero-shot task averages.
Table~\ref{tab:hard} compares SignRoundV2 and
\ours{}+SRV2 using the same calibration windows.
Preprocessing improves MMLU accuracy in every
setting, across both model families and both
2-bit and ternary quantization, often by several
points even where the zero-shot gain is small.
Knowledge-intensive evaluation thus exposes
benefits that commonsense averages understate.

\subsection{Effect of Preprocessing Across Quantizers}
\label{sec:agnostic}
\label{sec:plugin}

We compare quantizers applied to the original weights
and after preprocessing with \ours{}, using the same
calibration windows and no end-to-end refinement.
We then test whether the gain comes only from
the initial grid.

\begin{figure}[t]
\centering
\includegraphics[width=\columnwidth]
{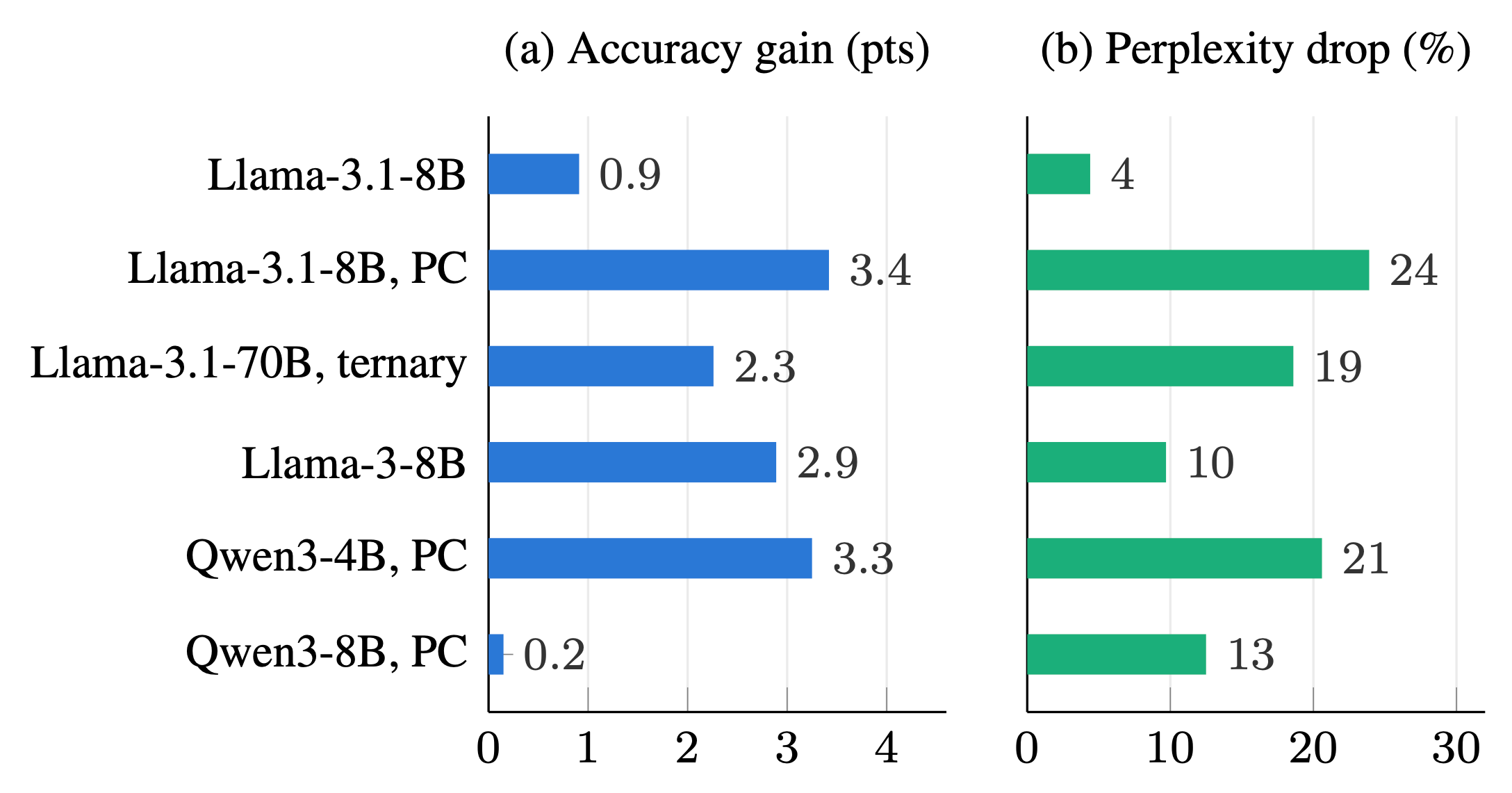}
\vspace{-20pt}
\caption{\textbf{Gain of \ours{}+SRV2 over SignRoundV2.} (a) Accuracy gain. (b) Perplexity reduction. PC denotes per-channel scales.}
\label{fig:srv2gain}
\end{figure}

\paragraph{Reduced dependence on the rounding backend.}
As shown in Figures~\ref{fig:teaser} and~\ref{fig:srv2gain},
preprocessing improves all three quantizers
on both model families.
Figure~\ref{fig:teaser} also shows that on the
original weights, RTN and GPTQ lose much of the
model's accuracy, while SignRoundV2, which learns
its own rounding, remains competitive, as
Tables~\ref{tab:llama31} and~\ref{tab:qwen} confirm.
Together with Tables~\ref{tab:llama31} and~\ref{tab:qwen},
Figure~\ref{fig:teaser} shows that after preprocessing
the three backends end up within about two points
of each other on both models.

RTN further illustrates the effect of preparing
the weights before rounding, since it performs
no rounding optimization of its own.
With \ours{}, plain RTN comes close to
SignRoundV2 applied to the original weights.

\paragraph{Additional benefits for a learned rounder.}
With SRV2, the gain is small on Llama-3.1-8B
($g{=}128$) and Qwen3-8B, where SignRoundV2 alone
already does well, but it grows in harder settings.
In every setting of Figure~\ref{fig:srv2gain},
preprocessing improves zero-shot accuracy and
lowers WikiText-2 perplexity.
The largest gains appear with per-channel scales,
the ternary grid, Llama-3-8B and Qwen3-4B, where
accuracy improves by two to more than three points
and perplexity drops by up to a quarter.

Preprocessing therefore improves both simple
and learned rounding backends, and the benefit
shows in accuracy, perplexity and knowledge
retention.

\begin{table}[t]
\centering
\caption{\textbf{Grid initialization versus full preprocessing} in front of the same SRV2 rounding step. Llama-3.1-8B, 2-bit $g{=}128$.}
\label{tab:isolation}
\small
\setlength{\tabcolsep}{4pt}
\begin{tabular*}{\columnwidth}{@{\extracolsep{\fill}} l rrr @{}}
\toprule
SRV2 input & Wiki$\downarrow$ & Acc$\uparrow$ & MMLU$\uparrow$ \\
\midrule
Original weights, own grid & 13.99 & 65.30 & 50.78 \\
Original weights, \ours{} initial grid & 14.62 & 65.75 & 49.77 \\
Full \ours{} preprocessing & \best{13.38} & \best{66.21} & \best{54.90} \\
\bottomrule
\end{tabular*}
\end{table}

\paragraph{Benefits beyond grid initialization.}
Table~\ref{tab:isolation} gives the same SRV2 step
three inputs to test whether its gain comes only
from the better initial grid.
The second input pairs the original weights with
the initial grid from \ours{}'s clip and orientation
search, before any shaping, and SRV2 starts from
this grid as it does from its own.
This grid raises
zero-shot accuracy slightly, but it raises perplexity
and lowers MMLU.
Only full preprocessing, which adds weight shaping
and prefix rescaling on top of that grid, lowers
perplexity and improves MMLU by about four points.
Grid initialization alone cannot replace it.

\subsection{Component Ablations and Mechanistic Analysis}
\label{sec:ablation}

We ablate \ours{}+GPTQ on Llama-3.1-8B with
$g=128$ and Qwen3-8B with per-channel scales,
using the same calibration windows for all variants.
Table~\ref{tab:ablation} separates the core components
from the choices of penalty formulation and
grid initialization.
We then examine how these components affect
weight alignment, cross-block output error,
and reconstruction across tokens.
The RTN error of a layer is $\lVert W-\mathrm{RTN}(W)\rVert_F/\lVert W\rVert_F$ on the final grid, the block output error is $\lVert F_b(\hat x_b;\widehat W_b)-y_b^\star\rVert_F/\lVert y_b^\star\rVert_F$ over all held-out tokens, and the per-token error is $\Ltok$ on calibration or held-out windows.

\begin{table*}[t]
\centering
\caption{\textbf{Ablation of \ours{}+GPTQ.} Llama-3.1-8B ($g{=}128$) and Qwen3-8B (per-channel), no refinement.}
\label{tab:ablation}
\small
\setlength{\tabcolsep}{6pt}
\begin{tabular*}{\textwidth}{
@{\extracolsep{\fill}} l rrr rrr @{}}
\toprule
& \multicolumn{3}{c}{Llama-3.1-8B}
& \multicolumn{3}{c}{Qwen3-8B} \\
\cmidrule(lr){2-4}\cmidrule(lr){5-7}
Variant
& Acc$\uparrow$ & $\Delta$Acc & PPL$\downarrow$
& Acc$\uparrow$ & $\Delta$Acc & PPL$\downarrow$ \\
\midrule
\textbf{Full \ours{}+GPTQ}
& \textbf{66.08} & -- & \textbf{13.52}
& \textbf{57.98} & -- & \textbf{10.49} \\
\midrule
\multicolumn{7}{l}{\emph{(a) Core components}} \\
Without shaping or prefix rescaling
& 48.32 & $-17.76$ & 40.97
& 46.05 & $-11.93$ & 16.29 \\
Without prefix rescaling
& 58.76 & $-7.32$ & 19.78
& 54.48 & $-3.50$ & 11.24 \\
Without grid attraction
& 64.20 & $-1.88$ & 15.34
& 55.25 & $-2.73$ & 11.25 \\
Without token balancing
& 65.32 & $-0.76$ & 13.76
& 56.75 & $-1.23$ & 10.96 \\
\midrule
\multicolumn{7}{l}{\emph{(b) Grid-attraction penalty}} \\
Unweighted penalty
& 63.45 & $-2.63$ & 16.40
& 56.44 & $-1.54$ & 11.10 \\
Raw rounding-error penalty
& 65.34 & $-0.74$ & 14.17
& 55.73 & $-2.25$ & 10.90 \\
\midrule
\multicolumn{7}{l}{\emph{(c) Grid initialization}} \\
Max-abs scaling ($c=1$)
& 64.31 & $-1.77$ & 13.77
& 40.20 & $-17.78$ & 35.10 \\
Unweighted clip score
& 65.13 & $-0.95$ & 13.59
& 58.61 & $+0.63$ & 10.61 \\
Fixed grid orientation ($z=z_0$)
& 63.18 & $-2.90$ & 17.50
& 47.49 & $-10.49$ & 12.11 \\
\bottomrule
\end{tabular*}
\end{table*}

Panel (a) of Table~\ref{tab:ablation} shows that
each core optimization component improves both
accuracy and perplexity on both model families.
Removing shaping and prefix rescaling reduces
accuracy by 17.8 points on Llama and 11.9 points
on Qwen.
Among the individual components, prefix rescaling
has the largest effect, followed by grid attraction
and token balancing.
The remaining panels examine which design choices
make grid attraction and initialization effective.

\begin{figure*}[t]
\centering
\includegraphics[width=\textwidth]{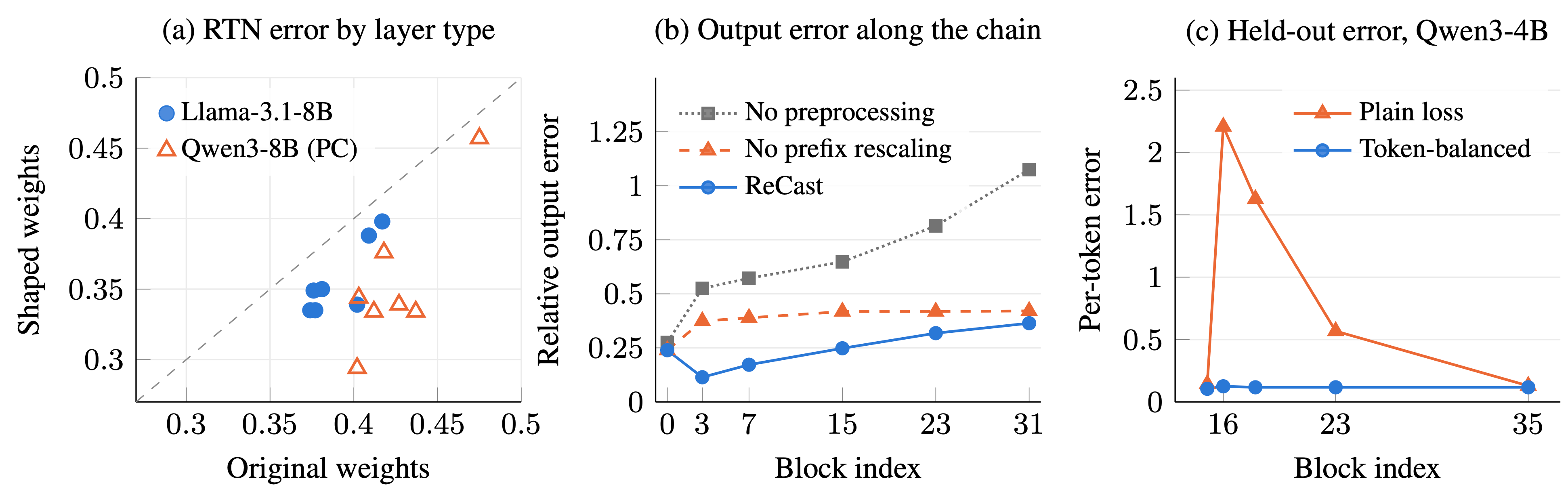}
\caption{\textbf{Effects of the components.} (a) RTN error of original and shaped weights, per layer type. (b) Block output error on Llama-3.1-8B. (c) Held-out per-token error $\Ltok$ on Qwen3-4B around a massive-activation block.}
\label{fig:mech}
\end{figure*}

\subsubsection{Grid-Aware Weight Shaping}

\paragraph{Weight alignment.}
We compare the original weights with the weights
after full \ours{} preprocessing on the same final
grid, so the change reflects all components rather
than grid attraction alone.
Averaged over blocks 0--7, the fraction of weights
within 0.1 grid step of a level rises from 21.1\% to
26.1\% on Llama-3.1-8B and from 24.8\% to 39.0\% on
Qwen3-8B, and the RTN error on the same final grid
drops by about 9\% and 17\%, respectively.
The reduction is larger for per-channel Qwen3-8B
than for group-wise Llama-3.1-8B.
Figure~\ref{fig:mech}(a) shows improvements
for every linear-layer type and nearly every
individual layer.
These changes require relative weight updates of
only 9--14\% and barely change the fraction of
clipped weights.
The alignment statistics are consistent with the
intended effect of grid attraction, but do not by themselves
explain the downstream gains, which also depend
on output reconstruction and cross-block
compensation.

\paragraph{Penalty formulation.}
As panel (b) of Table~\ref{tab:ablation} shows,
input-energy weighting improves the effectiveness
of grid attraction.
Removing $h_j$ from the penalty reduces accuracy
by 2.6 points on Llama and 1.5 points on Qwen.
On Llama, the unweighted penalty performs
worse than removing grid attraction entirely
(63.45 vs.\ 64.20).
This suggests that accounting for input-channel
energy helps direct weight updates toward
changes that matter for reconstruction.
Replacing the smooth sine penalty with raw
rounding error also reduces accuracy on both
models, particularly on Qwen.

\subsubsection{Cross-Block Error Compensation}

Prefix rescaling reduces the output error that
remains after shaping the current block.
Figure~\ref{fig:mech}(b) tracks each deployed
block's output against the full-precision stream
on Llama-3.1-8B.
Without shaping or prefix rescaling, relative
output error accumulates along the chain
and reaches 1.08 at the final block.
Shaping alone removes much of this growth,
but the error remains near 0.4 after
the first few blocks.

Adding prefix rescaling lowers the error
at block 3 from 0.37 to 0.11 and keeps it
below the shaping-only curve through
the final block.
The mean error across all 32 blocks decreases
from 0.407 to 0.258, a reduction of approximately
37\%.
Together with the accuracy losses from removing
prefix rescaling, these results support its role
in compensating for errors across the quantized
chain.

\subsubsection{Token-Balanced Reconstruction}

\paragraph{Generalization across tokens.}
Removing token balancing costs approximately
one accuracy point in the two 8B ablations,
but output diagnostics reveal a larger effect
on held-out reconstruction.
On Qwen3-4B, block 16 creates a mid-sequence
token whose squared norm is
$1.8\times10^4$ times the median.
With the plain ratio-of-sums loss, the per-token
error $\Ltok$ of the deployed block rises from
0.361 on calibration windows to 2.208 on
held-out windows.
Token balancing reduces these errors to
0.081 and 0.125, respectively.
The held-out error is approximately $18\times$
lower, and as Figure~\ref{fig:mech}(c) shows,
the improvement persists in subsequent blocks.

\paragraph{Failure case on Llama-2-7B.}
The effect is more pronounced on Llama-2-7B~\cite{touvron2023llama2}
with $g{=}128$ and \ours{}+GPTQ, where using the
plain loss reduces the five-task average accuracy
from 59.7 to 40.7.
Block 1 produces massive activations associated
with attention sinks~\cite{sun2024massive,xiao2024streamingllm} on approximately 0.2\%
of tokens.
Their squared hidden-state norms are $10^5$
to $2{\times}10^6$ times the median, and they dominate
$\sum_t\lVert y_{b,t}^\star\rVert^2$ in blocks 1--7.

The plain loss fits these tokens while leaving
per-token errors $\Ltok$ of 0.40--0.72 on the
remaining tokens, compared with 0.06--0.12
under token balancing.
The in-chain WikiText-2 perplexity probes
begin to diverge within the first few blocks
and reach 76 versus approximately 8.8 at
the final block.

\subsubsection{Grid Initialization}

As panel (c) of Table~\ref{tab:ablation} shows,
clip search and grid orientation also
affect quantization quality.
Replacing clip search with max-abs scaling
($c=1$) reduces accuracy by 1.8 points
on Llama and 17.8 points on Qwen.
Fixing the grid orientation reduces accuracy
by 2.9 and 10.5 points, respectively.
These results show that the initial grid
remains important even when weights are
subsequently shaped.

Input-energy weighting has a less consistent
effect on clip selection than on the
grid-attraction penalty.
Removing $h_j$ from the clip score reduces
Llama accuracy by 1.0 point, but increases
Qwen accuracy by 0.6 points while slightly
worsening perplexity.
Thus, clip search and orientation have
substantial effects, while the weighting of
the clip score matters less after shaping.

\subsection{Cost of \ours{}}
\label{sec:cost}

\begin{table}[t]
\centering
\caption{\textbf{Calibration cost of \ours{}+GPTQ} on one A100-80GB. GPU-resident is the full-run peak, and offloaded is the peak of one shaping step.}
\label{tab:cost}
\small
\setlength{\tabcolsep}{4pt}
\begin{tabular}{@{} l r rr @{}}
\toprule
& & \multicolumn{2}{c}{Peak GPU memory (GiB)} \\
\cmidrule(lr){3-4}
Model & Time (h) & GPU-resident & Offloaded \\
\midrule
Llama-3.1-8B  & 5.1  & 16.0 & 9.8 \\
Qwen3-32B    & 11.6 & 30.4 & 21.5 \\
Llama-3.1-70B & 31.6 & 54.1 & 38.2 \\
\bottomrule
\end{tabular}
\end{table}

As Table~\ref{tab:cost} shows, block-wise processing
quantizes all three models on a single A100-80GB.
For comparison, GSQ reports 10 and 68 hours for
Llama-3.1-8B and Llama-3.1-70B, respectively, on
8 H200 GPUs, while \ours{}+GPTQ takes 5.1 and
31.6 hours on a single A100-80GB.
Keeping calibration activations in pinned host
memory and transferring one micro-batch at a time
further reduces GPU memory during shaping.

\section{Conclusion}

We presented \ours{}, a preprocessing framework
for ultra-low-bit post-training quantization that
shapes each block's floating-point weights to
reconstruct full-precision outputs from the
quantized prefix and align with the grid, while
rescaling the prefix with its codes fixed. Experiments show that this
preprocessing benefits both simple and learned
rounding procedures across model sizes and
quantization settings.
After preprocessing, RTN and GPTQ recover much
of the accuracy lost when quantizing the
original weights, substantially narrowing
the performance gap between rounding backends.
Combining \ours{} with SignRoundV2 further
improves quantization quality, including
MMLU accuracy and performance under ternary
and per-channel quantization.
These results highlight weight preparation
and cross-block compensation as important
parts of ultra-low-bit quantization, and
\ours{} achieves these gains without a new codebook,
an architecture change or a specialized inference format.

\section*{Acknowledgements}
Zi Yang was partially supported by a University at Albany Start-up Award. Zi Yang and Penghang Yin were partically supported by UAlbany-IBM CEAIS Seed Awards. We thank the University at Albany for access to the DGX-prem system, on which part of the experiments were run. We gratefully acknowledge the use of the research computing resources of the Empire AI Consortium, Inc~\cite{Bloom2025EmpireAI}, with support from Empire State Development of the State of New York, the Simons Foundation, and the Secunda Family Foundation.

\section*{AI Usage Disclosure}
We used AI tools to assist with algorithm implementation, experiments, and
manuscript revision for clarity and readability. The authors reviewed all
AI-assisted contributions and take responsibility for the final content of this work, including text, claims, or artifacts produced with the aid of generative AI.

\bibliography{refs}
\bibliographystyle{mlsys2025}

\clearpage
\appendix
\section{Implementation Details}
\label{app:settings}

Table~\ref{tab:settings} lists the settings used for all \ours{} results unless a table or figure states otherwise. The same settings are used for every model size, bit width and rounding backend.

\begin{table}[h]
\centering
\caption{\textbf{Settings of \ours{}.}}
\label{tab:settings}
\small
\setlength{\tabcolsep}{4pt}
\begin{tabular*}{\columnwidth}{@{\extracolsep{\fill}} l l @{}}
\toprule
Setting & Value \\
\midrule
\multicolumn{2}{@{}l}{\emph{Calibration}} \\
Llama data & 512 FineWeb-Edu windows \\
Qwen3 data & 128 WikiText-2 training windows \\
Window length & 2048 tokens \\
Held-out windows & 64 (Llama), 16 (Qwen3) \\
Data seed & 0 \\
\midrule
\multicolumn{2}{@{}l}{\emph{Weight shaping and prefix rescaling}} \\
Steps per block & 1000 \\
Micro-batch & 2 windows \\
Optimizer & Adam \\
Learning rate, $\widetilde W_b$ & $2{\times}10^{-5}$ \\
Learning rate, current $s_b$ & $2{\times}10^{-5}$ \\
Learning rate, prefix $(s,z)$ & $2{\times}10^{-5}$ \\
Prefix width $w$ & 2 \\
Penalty weight $\lambda_\tau$ & linear from 0 to 1 \\
Token floor $\epsilon$ & $10^{-8}$ \\
Input energy $h_j$ & all calibration windows \\
\midrule
\multicolumn{2}{@{}l}{\emph{Grid initialization}} \\
Clipping ratios $c$ & $0.35,0.40,\dots,0.95,1$ \\
Selection & per group, Eq.~\eqref{eq:gridinit} \\
Signed zero-points & $\{z_0,z_0-1\}$, fixed \\
Asymmetric zero-points & $\{0,\tfrac12,\dots,M\}$, trained \\
\midrule
\multicolumn{2}{@{}l}{\emph{Rounding backends}} \\
RTN & no iterations \\
GPTQ & one pass, damping 0.01 \\
SRV2 & 500 iterations, batch 8 \\
\midrule
\multicolumn{2}{@{}l}{\emph{Optional scale refinement}} \\
Trained parameters & scales and optional zeros \\
Objective & KL to the full-precision model \\
Data & 16.8M FineWeb-Edu tokens \\
Learning rate & $10^{-5}$ \\
\bottomrule
\end{tabular*}
\end{table}

\paragraph{Rounding backends.}
RTN rounds the shaped weights to nearest on the grid from preprocessing. GPTQ runs once per layer on the shaped weights with the grid fixed, using the inputs recomputed through the rescaled prefix. SRV2 is the block-level rounding step of the official SignRoundV2 implementation with its default settings, including its loss filtering, scale multipliers and best-iterate selection. The SignRoundV2 baseline runs the same implementation on the original weights and the same calibration windows.

\paragraph{Storage.}
The signed format stores codes and one 16-bit scale per group, which gives $B+16/g$ bits per weight, for example 2.125 at $B{=}2$ and $g{=}128$. The asymmetric format adds a 16-bit zero-point per group. Ternary codes take $\log_2 3$ bits, which gives 1.71 bits per weight at $g{=}128$.

\paragraph{Evaluation.}
Zero-shot accuracy uses lm-eval. Llama results report \texttt{acc\_norm} averaged over ARC-Challenge, ARC-Easy, HellaSwag, PIQA and WinoGrande, and Qwen3 results report the nine-task average of ADMM-Q. Perplexity is measured on WikiText-2 and C4 with context length 2048. MMLU is evaluated 5-shot without a chat template.

\end{document}